%% file: main.tex
\documentclass[10pt,twocolumn,letterpaper]{article}

\usepackage{ulem}
\usepackage{multirow}
\usepackage{tabularx}
\usepackage[pagenumbers]{cvpr}

\definecolor{cvprblue}{rgb}{0.21,0.49,0.74}
\usepackage[breaklinks,colorlinks,allcolors=cvprblue]{hyperref}

\title{Extreme Face Super-Resolution via Restoration-Oriented Prior Representation Learning}

\author{Chenyang Wang\qquad Junjun Jiang\qquad Kui Jiang\qquad Zhaolin Wan\qquad Xianming Liu}

\begin{document}
\maketitle
\input{sec/0_abstract}
\input{sec/introduction}
\input{sec/related}
\begin{figure*}[t]
\centering
\includegraphics[width=0.96\linewidth]{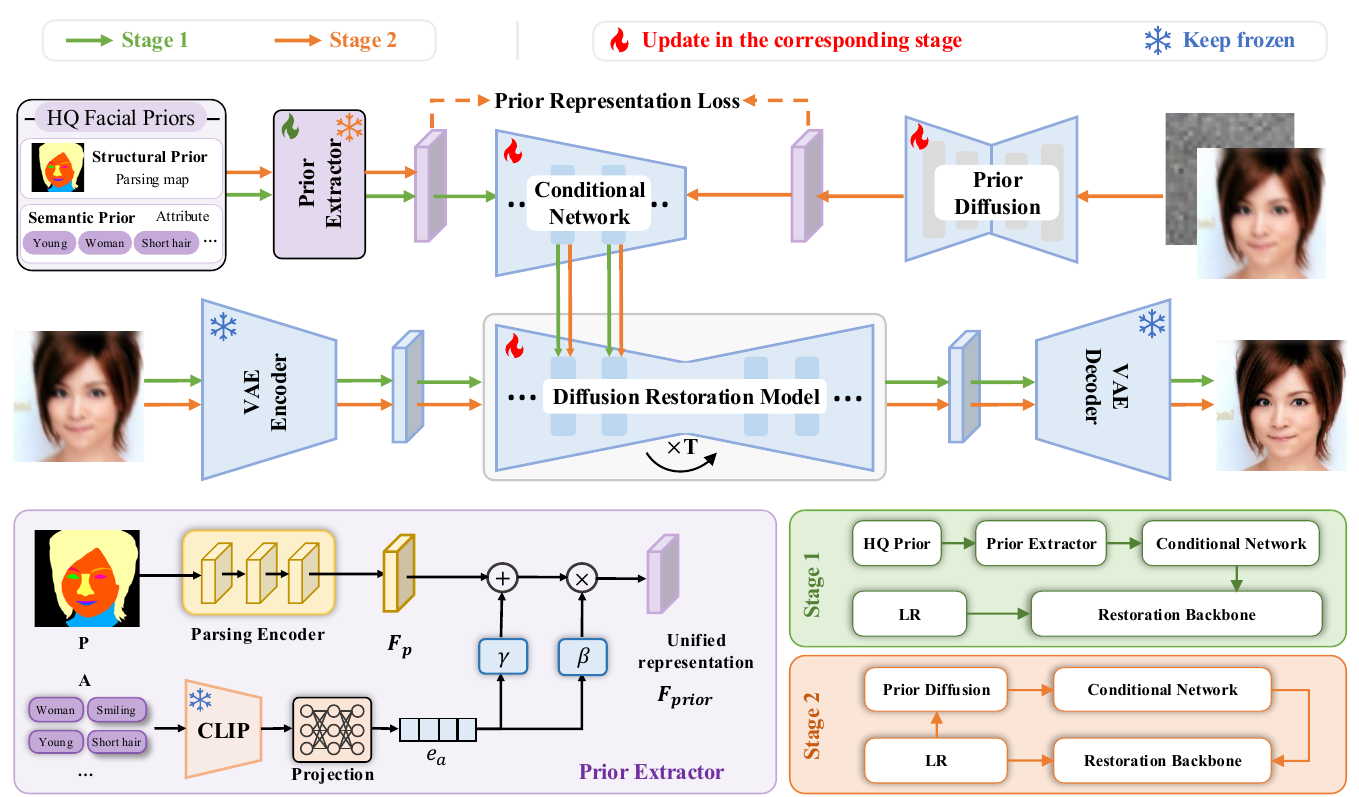}
\caption{Framework of PriorNet. Stage 1:
A prior extractor encodes HR-derived parsing maps and attribute descriptions into a unified representation. A multi-scale conditioning network injects the resulting prior features into the diffusion restoration backbone, allowing the restoration objective to guide representation learning through joint optimization.
Stage 2: With the prior extractor frozen, its outputs supervise an LR-conditioned diffusion model. The prior generator and the restoration pathway are trained in the same stage, with the restoration pathway learning to use the generated representations. At inference, PriorNet generates the guiding representation and restores the face from the LR image alone. Symbols indicate which modules are updated or frozen in each stage.}
\label{fig_overview}
\end{figure*}
\input{sec/method_new}
\input{tab/com_fsr}
\input{sec/experiment}

\section{Conclusion}\label{conclusion}
We propose PriorNet, a framework for extreme face super-resolution that learns restoration-oriented representations from multi-modal facial priors available during training. By integrating facial parsing maps and attribute descriptions into a unified representation and optimizing it jointly with the restoration model, PriorNet learns prior guidance tailored to the reconstruction task. An LR-conditioned diffusion model further generates this representation directly from low-resolution inputs, eliminating the need for explicit prior estimation or external descriptions at inference. This design provides an effective way to exploit rich facial knowledge from high-quality training data, even when only severely degraded observations are available. Experiments on extreme face super-resolution and blind face restoration demonstrate the effectiveness of PriorNet.

\normalem
{
    \small

\input{references.tex}
}

\end{document}

%% file: sec/0_abstract.tex
\begin{abstract}
Extreme face super-resolution aims to reconstruct high-resolution face images from extremely low-resolution observations, where the severe loss of structural and appearance cues makes faithful reconstruction highly challenging. Facial priors can guide reconstruction, but structural priors estimated from such inputs may be inaccurate, while external attribute descriptions are not necessarily available at inference. During training, however, paired high-resolution images provide access to higher-quality facial priors. This motivates PriorNet, a framework that learns restoration-oriented representations from training-time multimodal priors and generates them from low-resolution inputs to guide reconstruction. Specifically, a prior extractor combines facial parsing maps and attribute descriptions into a unified representation through attribute-conditioned modulation. Joint optimization with a diffusion transformer-based restoration model allows the restoration objective to shape the representation through a multi-scale conditioning pathway. An LR-conditioned diffusion model then learns to generate this representation using targets from the frozen extractor. At inference, the generated representation guides reconstruction without requiring separate prediction of explicit priors or externally supplied descriptions.Experimental results demonstrate that our method achieves state-of-the-art performance, improving both quantitative metrics and visual quality.
\end{abstract}

%% file: sec/introduction.tex
\section{Introduction}
Face super-resolution (FSR) aims to reconstruct high-resolution (HR) face images from low-resolution (LR) observations. By recovering facial details, FSR can support downstream tasks such as face recognition and facial analysis, motivating extensive research into effective reconstruction methods \cite{li2025survey,jiang2021deep}. Early approaches use convolutional networks to learn direct LR-to-HR mappings \cite{wang2023sfmnet,wan2025attention}, while subsequent generative methods incorporate adversarial learning and diffusion modeling to reconstruct perceptually realistic facial details \cite{chan2021glean,wang2021gfpgan,yue2024difface,wang2025osdface}. Despite these advances, FSR remains particularly challenging when the input resolution is extremely low. Facial structure, fine-grained attributes, and identity-related cues are severely diminished, leaving multiple HR faces to be consistent with the same observation. Consequently, the reconstructed face may appear realistic
yet fail to faithfully preserve the target person's
facial characteristics.

To better constrain facial structure and appearance during reconstruction, existing methods incorporate structural and semantic facial priors. Structural priors describe the organization of facial structure: landmarks specify keypoint locations, parsing maps delineate semantic facial regions
\cite{yu2023multiprior,li2024plgnet}, and 3D facial models characterize facial shape and pose \cite{zhu2022blind,3dffusion}. These cues help constrain the spatial arrangement and geometry of the reconstructed face.
Textual semantic priors describe facial attributes, such as hairstyle, expression, and accessories, providing appearance-related guidance through natural-language conditions \cite{gandikota2024text,11574595}. Despite their different forms, these priors share the goal of providing guidance for faithful face reconstruction.

\begin{figure}[t]
\centering
\includegraphics[width=\linewidth]{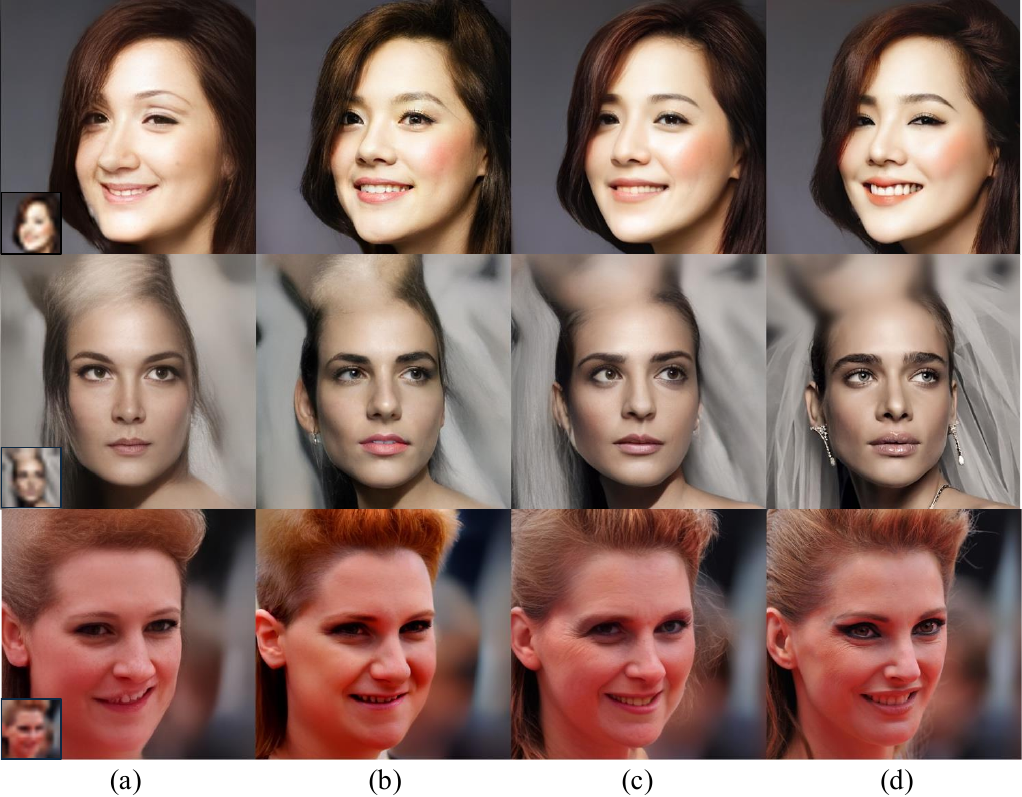}
\caption{Visual quality comparison. (a): DR2; (b): GeoMAR; (c): Ours; (d): HR face. The bottom-left corner is $\times$32 LR face.}
\label{fig_1}
\end{figure}

However, obtaining useful prior guidance at inference is
challenging when only an extremely LR face is available. Structural priors often require estimation from the input, where missing facial cues can lead to inaccurate predictions and potentially misleading guidance. Textual conditions, in contrast, may be provided externally and are not necessarily available in an LR-only setting.  Thus, using these priors as explicit conditions makes their availability and reliability a prerequisite for effective guidance. This raises a question: are facial priors in their explicit forms necessary for face reconstruction? In fact, regardless of their explicit forms, facial priors provide additional
information to guide face reconstruction. What the restoration model ultimately needs is the facial information within these priors that is useful for recovering the target appearance, structure, and identity. Consequently, we seek to learn this restoration-relevant information without requiring the explicit reconstruction of each prior. This leads us to explore whether explicit facial priors can be transformed into a representation for guiding reconstruction through the restoration task itself. During training, paired HR images
provide high-quality multimodal priors. These priors
offer an opportunity to learn a unified representation, with the restoration objective guiding the transformation of their information into features that support recovery of the target face. The resulting representation can then serve as a learning target for generation from the LR input, making this guidance available at inference without separately recovering each explicit prior. This removes the need to obtain or estimate individual prior modalities at inference, avoiding direct reliance on potentially missing or inaccurate explicit conditions.

Following this idea, we propose PriorNet, a framework for extreme face super-resolution. PriorNet first learns a unified prior representation by jointly optimizing a prior extractor and the restoration network. The extractor encodes HR-derived multimodal priors, and a ControlNet-style conditioning network transforms the representation into multi-scale features to guide a diffusion transformer-based restoration backbone. Through this conditioning pathway, the restoration objective guides the extractor to retain information that supports reconstruction. Then, we freeze the prior extractor and train an LR-conditioned diffusion model to generate this representation from the LR image, while simultaneously fine-tuning the restoration pathway with the generated representations to adapt it from HR-derived to generated guidance. At inference, the prior generator and conditioning network supply multi-scale guidance to the restoration backbone, requiring only the LR image. Our main contributions are summarized as follows:
\begin{itemize}
    \item We propose PriorNet for extreme face super-resolution, using the restoration objective to shape a unified representation of multimodal prior information, rather than explicitly reconstructing individual facial priors.

    \item We develop a prior representation learning and generation scheme that uses HR-derived priors during training and an LR-conditioned diffusion model at inference, providing unified restoration guidance from LR face alone.

    \item Experiments on extreme face super-resolution and blind face restoration verifies the effectiveness of PriorNet.
\end{itemize}

%% file: sec/related.tex
\section{Related Work}

\subsection{Face Super-Resolution}

Face super-resolution (FSR) reconstructs HR facial images
from LR observations. Due to its wide range of real-world applications, it has long been a challenging task and garnered significant attention. Early works focused on data-driven approaches, where convolutional neural networks were used to learn the mapping between LQ and HQ images \cite{bccnn}, while subsequent approaches improve feature modeling through spatial attention, component relationships, and spatial-frequency interactions \cite{chen2020learning,bao2022attention,wang2023sfmnet,wan2025attention}. However, these methods often struggle with restoring rich facial details. To improve perceptual quality, generative approaches introduce adversarial learning to synthesize more realistic facial textures \cite{he2022gcfsr,wang2021gfpgan,chan2021glean,wang2022panini,hu2023dear}. Beyond GAN-based approaches, diffusion models have been explored for face reconstruction through iterative denoising \cite{ho2020denoising,song2020score,gao2023implicit,li2025interlcm,chen2024toward,saharia2022SR3,wang2025osdface,authface,Xie_2024_CVPR,liu2025implicitidm++}. Representative methods include DR2 \cite{wang2023dr2}, DifFace \cite{yue2024difface}, and WaveFace \cite{miao2024waveface}, which explore degradation removal,input-conditioned restoration, and frequency-aware reconstruction, respectively.

 However, FSR is a challenging ill-posed problem. To address this problem, incorporating prior knowledge has become a key strategy. Structural priors, including parsing maps, landmarks, and 3D facial models, provide information about facial layout and geometry \cite{yu2023multiprior,li2024plgnet,hu2020face,hu2021face,3dffusion,chen2021psfrgan}. Text-guided methods introduce semantic constraints through facial attribute descriptions or instructions,  providing appearance cues that may be difficult to infer from degraded observations \cite{gandikota2024text,tbfr,a2bfr,11574595}.
 Reference-based methods exploit additional face images of the same identity to supply identity-related appearance information \cite{yin2025refstar,li2020enhanced,hsiao2024ref,varanka2024pfstorer,tao2024overcoming}. By transferring relevant features from reference images, these methods supplement the limited information in the input, although
their application depends on the availability of suitable references. Beyond these forms of guidance, learned facial dictionaries and codebooks provide reusable representations for recovering missing details \cite{li2020blind,li2022learning,wang2023restoreformer++,tsai2024dual,zhou2022codeformer}. Such methods associate degraded input features with learned facial entries, drawing on stored structural and appearance information to support reconstruction. Together, these studies demonstrate the value of facial prior knowledge and the variety of ways in which it can be incorporated into restoration. We explore using training-time multimodal priors to learn a unified representation shaped by the restoration objective, and generating this representation from LR inputs to provide guidance without separately obtaining explicit priors at inference.

\subsection{Diffusion Models}
Diffusion models generate samples by learning to reverse
a progressive noise corruption process. DDPMs formulate generation as a learned reverse Markov chain \cite{ho2020denoising}, while score-based models describe generation through score estimation and reverse-time stochastic differential equations \cite{song2020score}.
Subsequent research improves sampling efficiency and
extends diffusion modeling beyond the pixel space. DDIM enables generation with fewer denoising steps \cite{song2021ddim}, while latent diffusion models reduce
the computational cost of high-resolution synthesis by
operating in a compressed latent space and support flexible
conditioning through cross-attention \cite{rombach2022high}.
Beyond sampling strategies and representation spaces,
recent work also investigates the architecture of the
denoising network. Diffusion Transformers (DiTs) replace the commonly used U-Net backbone with Transformers operating on latent patch tokens, demonstrating the scalability of
Transformer-based diffusion modeling \cite{peebles2023scalable}. Building on these developments, we adopt  DiT as the restoration backbone for extreme face super-resolution.

%% file: sec/method_new.tex
\section{Methodology}

\subsection{Overview}

Given a low-resolution face image $\mathbf{I}_{LR}$, PriorNet aims to reconstruct its high-resolution counterpart by generating a unified prior representation that provides auxiliary guidance for FSR. Our key idea is to exploit high-quality facial priors available during training to learn restoration-relevant information, and then generate this information directly from LR input at inference. As shown in Fig. \ref{fig_overview}, PriorNet consists of a diffusion-based restoration backbone, a prior extractor, a multi-scale conditional network, and a prior diffusion generator. The framework is trained in two stages.

\textbf{Stage 1: Restoration-oriented prior representation learning.} Given a paired HR image $\mathbf{I}_{HR}$, we extract its facial parsing map $\mathbf{P}$ and attribute description $\mathbf{A}$. The prior extractor $\mathcal{E}_{\phi}$ encodes these heterogeneous priors into a unified representation $\mathbf{F}_{prior}$. A conditioning network $\mathcal{C}_{\psi}$ transforms this representation into multi-scale features that guide the diffusion restoration backbone. By jointly optimizing the prior extractor and restoration pathway, the reconstruction objective shapes the unified representation to retain information useful for recovering the target face.

\textbf{Stage 2: LR-conditioned prior representation generation.} We freeze the prior extractor and use its outputs as supervision targets to train an LR-conditioned diffusion generator $\mathcal{G}_{\delta}$. Given an LR image, the generator learns to produce the corresponding unified representation without explicitly estimating individual facial priors. Meanwhile, the restoration pathway is jointly fine-tuned using the generated representations to adapt to the predicted guidance.

At inference, the prior generator produces a unified representation from the LR input, which is subsequently transformed into multi-scale guidance for the restoration backbone. Thus, the entire framework reconstructs the HR face using only the LR image, without requiring explicit facial priors or external descriptions.

\subsection{Diffusion Restoration Backbone}

We adopt a diffusion transformer (DiT) as the restoration backbone to reconstruct HR facial details from extremely low-resolution observations. Let $\mathcal{E}$ and $\mathcal{D}$ denote the pretrained VAE encoder and decoder, respectively. Given a paired LR-HR image, we encode the HR target and the resized LR observation into the latent space:
\begin{equation}
\mathbf{z}_0=\mathcal{E}(\mathbf{I}_{HR}),\qquad
\mathbf{z}_{LR}=\mathcal{E}(\widetilde{\mathbf{I}}_{LR}),
\end{equation}
where $\widetilde{\mathbf{I}}_{LR}$ denotes the LR image resized to the target resolution. The VAE encoder and decoder remain frozen during training. Rather than generating the HR latent from an independent Gaussian distribution, we adopt a residual-shifting diffusion formulation that progressively shifts the HR latent toward the LR latent while introducing Gaussian noise:
\begin{equation}
\mathbf{z}_t=
\mathbf{z}_0+
\eta_t(\mathbf{z}_{LR}-\mathbf{z}_0)
+\kappa\sqrt{\eta_t}\boldsymbol{\epsilon},
\quad
\boldsymbol{\epsilon}\sim\mathcal{N}(\mathbf{0},\mathbf{I}),
\end{equation}
where $\{\eta_t\}_{t=1}^{T}$ is an increasing noise schedule and $\kappa$ controls the noise magnitude. This formulation incorporates the LR observation into the diffusion process, providing a low-resolution reference for HR reconstruction.

Given the noisy latent $\mathbf{z}_t$, the restoration transformer predicts the clean HR latent conditioned on the LR latent and multi-scale prior guidance:
\begin{equation}
\widehat{\mathbf{z}}_0
=f_{\theta}(\mathbf{z}_t,\mathbf{z}_{LR},t;\mathbf{C}),
\end{equation}
where $\mathbf{C}$ denotes the multi-scale features generated by the conditioning network. The predicted clean latent determines the reverse transition:
{\footnotesize
\begin{equation}
\begin{aligned}
p_{\theta}(\mathbf{z}_{t-1}
\mid \mathbf{z}_t,\mathbf{z}_{LR},\mathbf{C})
=\mathcal{N}\left(
\frac{\eta_{t-1}}{\eta_t}\mathbf{z}_t
+\frac{\alpha_t}{\eta_t}\widehat{\mathbf{z}}_0,
\kappa^2\frac{\alpha_t}{\eta_t}\mathbf{I}
\right),
\end{aligned}
\end{equation}}
where $\alpha_t=\eta_t-\eta_{t-1}$ and $\eta_0=0$. Iterative reverse sampling produces the restored HR latent, which is decoded by the VAE decoder to obtain the final face image.

\subsection{Restoration-Oriented Prior Representation Learning}

\textbf{Modality-Specific Feature Encoding.} During training, paired HR images provide access to high-quality facial priors that are difficult to obtain reliably from extremely degraded inputs. We use facial parsing maps $\mathbf{P}$ and attribute descriptions $\mathbf{A}$ as complementary structural and semantic priors. Parsing maps describe the spatial organization of facial components, while attribute descriptions provide appearance-related information, such as hairstyle, expression, and accessories. Since these two modalities have different representations, we encode them separately. Specifically, a convolutional encoder $\mathcal{E}_p$ extracts spatial features from the parsing map, while a pretrained CLIP \cite{clipradford2021learning} text encoder followed by a learnable projection denoted as $\mathcal{E}_a$ extracts semantic features from the attribute description:
\begin{equation}
\mathbf{F}_p=\mathcal{E}_p(\mathbf{P}),
\qquad
\mathbf{e}_a=\mathcal{E}_a(\mathbf{A}),
\end{equation}
where $\mathbf{F}_p$ retains the spatial structure of $\mathbf{P}$ and $\mathbf{e}_a$ provides a semantic representation of $\mathbf{A}$.

\textbf{Attribute-Conditioned Prior Fusion. }Simply combining the two modalities does not explicitly model how semantic attributes influence facial structure. We therefore use attribute-conditioned modulation to integrate semantic information into the spatial parsing features. Specifically, the attribute embedding predicts channel-wise affine parameters $\boldsymbol{\gamma}$ and $\boldsymbol{\beta}$, which modulate the parsing features:
\begin{equation}
\mathbf{F}_{prior}
=
\boldsymbol{\gamma}(\mathbf{e}_a)
\odot\mathbf{F}_p
+
\boldsymbol{\beta}(\mathbf{e}_a),
\end{equation}
where $\odot$ denotes element-wise multiplication, and the modulation parameters are broadcast across the spatial dimensions. This operation preserves the spatial organization provided by the parsing features while adjusting their responses according to semantic attributes. The resulting unified representation is expressed as
\begin{equation}
\mathbf{F}_{prior}=\mathcal{E}_{\phi}(\mathbf{P},\mathbf{A}),
\end{equation}
where $\mathcal{E}_{\phi}$ is the whole prior extractor. Importantly, $\mathbf{F}_{prior}$ is not required to reproduce either input modality in its original form. Instead, its content is shaped by the subsequent restoration objective to retain information useful for FSR.

\textbf{Multi-Scale Restoration Guidance. }The unified prior representation must be adapted to the feature space of the restoration backbone before it can provide effective guidance. We therefore introduce a multi-scale conditioning network $\mathcal{C}_{\psi}$, which transforms the unified representation into a set of guidance features:
\begin{equation}
\{\mathbf{c}^{(\ell)}\}_{\ell=1}^{L}
=\mathcal{C}_{\psi}(\mathbf{F}_{prior}),
\end{equation}
where $L$ denotes the number of guidance scales.

To incorporate these features into the DiT backbone, we select a prior feature map $\mathbf{c}^{(s(\ell))}$ for each injection location $\ell$. Its spatial resolution is aligned with that of the corresponding restoration feature map $\mathbf{h}^{(\ell)}$ through nearest-neighbor interpolation. A scale-specific $1\times1$ convolution then projects the prior features to the required channel dimension, followed by residual addition:
\begin{equation}
\widetilde{\mathbf{h}}^{(\ell)}
=
\mathbf{h}^{(\ell)}
+
\operatorname{Conv}_{1\times1}
\left(
\operatorname{Resize}_{H_\ell,W_\ell}
\left(\mathbf{c}^{(s(\ell))}\right)
\right).
\end{equation}
The weights and biases are initialized to zero, ensuring that prior branch initially leaves restoration features unchanged. %

\textbf{Learning under the Restoration Objective. }Although attribute-conditioned modulation produces a unified representation, combining heterogeneous priors alone does not guarantee that the resulting features are useful for reconstruction. We therefore optimize the prior extractor together with the conditioning network and restoration backbone, using reconstruction objective to guide representation learning. For a randomly sampled timestep $t$, the restoration backbone predicts the clean HR latent according to Eq. (3). The corresponding reconstructed image is
\begin{equation}
\widehat{\mathbf{I}}_0=\mathcal{D}(\widehat{\mathbf{z}}_0).
\end{equation}
We define the restoration loss as a combination of latent reconstruction and image-space perceptual supervision:
{\scriptsize
\begin{equation}
\mathcal{L}_{rest}
=
\mathbb{E}_{\mathbf{I}_{LR},\mathbf{I}_{HR},t,\boldsymbol{\epsilon}}
\left[
\frac{\|\widehat{\mathbf{z}}_0-\mathbf{z}_0\|_2^2}{N_z}
+
\lambda_{perc}
\mathcal{L}_{LPIPS}
(\widehat{\mathbf{I}}_0,\mathbf{I}_{HR})
\right],
\end{equation}}
where $N_z$ denotes the number of latent elements and $\lambda_{perc}$ is weight. The first-stage optimization is formulated as
\begin{equation}
\min_{\phi,\psi,\theta}\mathcal{L}_{rest}.
\end{equation}
Here, $\phi$, $\psi$, and $\theta$ denote the trainable parameters of the prior extractor, conditioning network, and restoration pathway, respectively. Through this joint optimization, gradients from the reconstruction objective propagate through the conditioning pathway to the prior extractor. Consequently, the unified representation is learned according to its contribution to the final restoration rather than the independent reconstruction of individual prior modalities.

\subsection{LR-Conditioned Prior Representation Generation}

After learning the unified prior representation in Stage 1, we train a conditional diffusion model to generate it directly from an LR image. This stage transfers the restoration-relevant information encoded by the frozen prior extractor to a generator that operates solely on LR observations.

\textbf{Prior Representation Supervision. } We first freeze the prior extractor $\mathcal{E}_{\phi}$ and use its output as target representation:
\begin{equation}
\mathbf{F}_{prior}^{*}
=
\operatorname{sg}
\left(
\mathcal{E}_{\phi}(\mathbf{P},\mathbf{A})
\right),
\end{equation}
where $\operatorname{sg}(\cdot)$ denotes the stop-gradient operation.
We then apply a forward diffusion process to perturb the target representation with Gaussian noise. At a randomly sampled timestep $\tau$, the noisy representation $\mathbf{F}_{\tau}$ is obtained according to the predefined diffusion schedule. A conditional denoiser $\boldsymbol{\epsilon}_{\delta}$ predicts the added noise using the noisy representation, LR image, and diffusion timestep:
\begin{equation}
\widehat{\boldsymbol{\epsilon}}
=
\boldsymbol{\epsilon}_{\delta}
(\mathbf{F}_{\tau},\mathbf{I}_{LR},\tau).
\end{equation}
The prior representation loss is defined as
\begin{equation}
\mathcal{L}_{prior}
=
\mathbb{E}_{\mathbf{I}_{LR},\mathbf{I}_{HR},\tau,\boldsymbol{\epsilon}}
\left[
\frac{1}{N_F}
\left\|
\boldsymbol{\epsilon}
-
\boldsymbol{\epsilon}_{\delta}
(\mathbf{F}_{\tau},\mathbf{I}_{LR},\tau)
\right\|_2^2
\right],
\end{equation}
where $N_F$ denotes the number of elements in the prior representation. By learning to denoise HR-derived representation conditioned on LR input, the generator learns to recover the unified facial information required for restoration without separately estimating parsing maps or attribute.

\textbf{Joint Optimization with Generated Guidance.}
Training prior generator alone does not guarantee that its predictions will be fully compatible with  restoration pathway, since generated representations may differ from HR-derived representations in Stage 1. We therefore jointly optimize the prior generator and restoration pathway using generated representations as guidance. Specifically, we obtain a generated representation through conditional reverse diffusion:
\begin{equation}
\widehat{\mathbf{F}}_{prior}
=
\mathcal{G}_{\delta}(\mathbf{I}_{LR};\boldsymbol{\xi}),
\qquad
\boldsymbol{\xi}\sim\mathcal{N}(\mathbf{0},\mathbf{I}),
\end{equation}
and transform it into multi-scale guidance:
\begin{equation}
\widehat{\mathbf{C}}
=
\mathcal{C}_{\psi}(\widehat{\mathbf{F}}_{prior}).
\end{equation}
The restoration pathway is initialized from the Stage 1 checkpoint. We then jointly optimize the prior generator, conditioning network, and restoration parameters:
\begin{equation}
\min_{\delta,\psi,\theta}
\mathcal{L}_{rest}
\big|_{\mathbf{C}=\widehat{\mathbf{C}}}
+
\lambda_{prior}\mathcal{L}_{prior},
\end{equation}
where $\lambda_{prior}$ is weight of prior representation supervision. The two loss terms play complementary roles. The prior loss explicitly constrains the generator to reproduce the unified representations learned in Stage 1, while the restoration loss encourages the generated representations to provide effective guidance for HR reconstruction. In particular, the restoration loss also updates generator through the predicted representation, allowing it to adapt its outputs to the restoration task. This joint optimization maintains the learned prior representation as an explicit generation target while adapting the restoration pathway to the generated guidance.

\textbf{Inference. }At inference, given an LR face, the prior generator first predicts unified prior representation, which is transformed by the conditioning network into multi-scale guidance features. The restoration backbone then uses these features together with the LR latent to progressively reconstruct the HR latent through reverse diffusion. Finally, the restored latent is decoded into the HR face image. The entire process requires only LR input without explicit prior estimation or externally supplied attribute descriptions.

%% file: tab/com_fsr.tex
\begin{table*}[t]
\centering
\caption{Quantitative comparison on CelebA-Test dataset for extreme face super-resolution. The \textbf{bolded} and \underline{underlined} values represent the first-best and the second-best performance.}
\resizebox{1\linewidth}{!}{
\begin{tabular}{lccccccccccccccc}
\toprule
\scriptsize
 \multirow{2}{*}{\textbf{Methods}}&\multicolumn{7}{c}{$\times$32}&\multicolumn{7}{c}{$\times$64}\\
 & \textbf{PSNR$\uparrow$} & \textbf{SSIM$\uparrow$} & \textbf{LPIPS$\downarrow$} & \textbf{FID$\downarrow$} & \textbf{NIQE$\downarrow$} & \textbf{IDD$\downarrow$} & \textbf{LMD$\downarrow$}& \textbf{PSNR$\uparrow$} & \textbf{SSIM$\uparrow$} & \textbf{LPIPS$\downarrow$} & \textbf{FID$\downarrow$} & \textbf{NIQE$\downarrow$} & \textbf{IDD$\downarrow$} & \textbf{LMD$\downarrow$}\\ %
\midrule

HiFaceGAN \cite{yang2020hifacegan} &21.40 & 0.6043&0.4662 &60.26&4.711 &0.8168&5.39&18.20 &0.5427&0.5177&87.01&4.686&0.9628&10.02\\

PSFRGAN \cite{chen2021psfrgan}&20.80 &0.5682 &0.3666&59.26&4.052&1.2065 &6.38& 18.27 & 0.4916&0.5004&88.97&4.409&1.6293&10.34\\
CodeFormer \cite{zhou2022codeformer}& \underline{21.79}&\underline{0.6598}&\underline{0.3127}&25.05&4.548&0.9826&4.48&\underline{19.27}&\underline{0.6249}&\underline{0.4104}&47.79&4.681& 1.2145& \underline{7.10} \\

PGDiff \cite{yang2023pgdiff} &19.32&0.5380&0.3798&28.21&4.098&1.1980&7.20&12.06&0.5151&0.4778&49.03&\underline{3.892}&1.3747&12.72\\
DR2 \cite{wang2023dr2}&21.26& 0.6247& 0.3520 & 38.27&4.832&1.1716&6.89&18.74&0.5876&0.4505&62.98&5.322&1.3600&10.86\\
InterLCM \cite{li2025interlcm}& 21.35& 0.5944&0.3952&\underline{18.59}&4.102&\underline{0.7538}&\underline{3.76}&18.19&0.5371&0.4529&\underline{30.32}&4.171&\underline{0.9434}&7.22\\

GeoMAR \cite{gan2026geomar}& 20.92 &0.5821 &0.3139 &19.79&\underline{3.978}&1.0120&5.55&18.14&0.5338&0.4414&34.45&4.666&1.2350&8.38 \\

Ours & \textbf{22.16}&\textbf{0.6722} &\textbf{0.3114} &\textbf{18.38}&\textbf{3.655}&\textbf{0.7423}& \textbf{3.67}&\textbf{19.83}&\textbf{0.6348}&\textbf{0.3822}& \textbf{29.43}& \textbf{3.832}&\textbf{0.9301}&\textbf{6.98 }\\

\bottomrule
\end{tabular}
}
\label{com_fsr}
\end{table*}

\begin{figure*}[t]
\centering
\includegraphics[width=\linewidth]{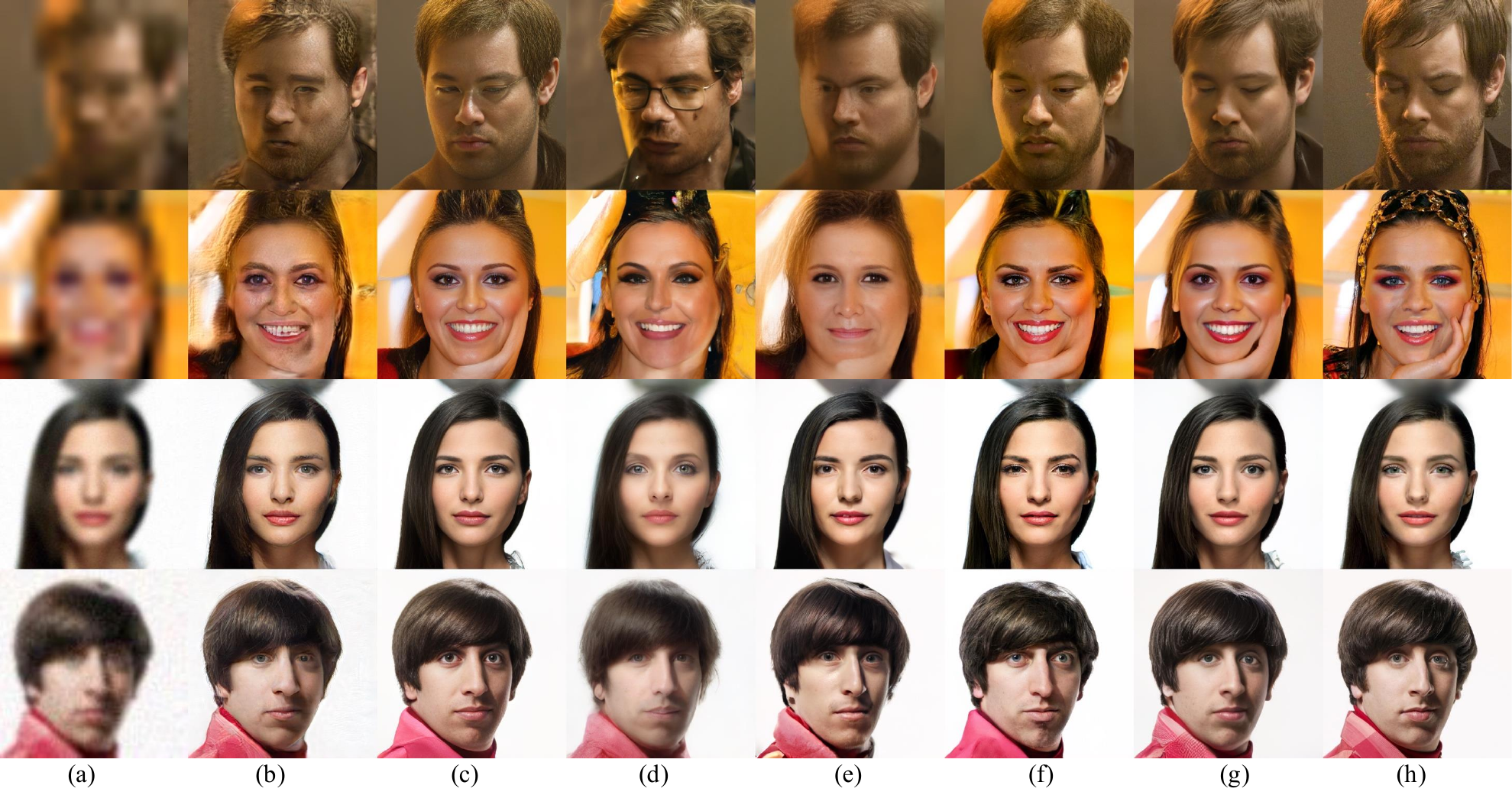}
\caption{Visual quality comparison. (a): Low-quality input; (b): PSFRGAN; (c): CodeFormer; (d): PGDiff; (e): DR2; (f): GeoMAR; (g): Ours; (h): High-quality face image. The top two are the results of face super-resolution while the bottom two are blind face restoration.}
\label{fig_com_syn}
\end{figure*}

%% file: sec/experiment.tex
\section{Experiments}

\textbf{Datasets and Degradation}: We train our model with FFHQ \cite{karras2019styleffhq} dataset which consists of 70,000 high-quality face images. All the face images are resized into 512$\times$512 as ground truth. For evaluation, we adopt CelebA-Test \cite{CelebAMask-HQ} comprised of 3,000 high-quality faces as test dataset. For extreme face super-resolution, we generate LR by downsampling GT by factors of $\times32$ and $\times64$, respectively. For blind face restoration, we synthesize input following \cite{wang2021gfpgan}:
\begin{equation}
I_{\mathrm{LQ}} =
\mathcal{J}_{q}\left(
(I_{\mathrm{HQ}} * k)\downarrow_{s} + n
\right),
\end{equation}
where $k$ is blur kernel, $s$ is downsampling factor, $n$ is noise and $\mathcal{J}_{q}$ is JPEG compression with quality factor $q$. %

\textbf{Evaluation Metrics}: We adopt seven widely-used evaluation metrics, including pixel-wise metrics (PSNR and SSIM) and perceptual metric LPIPS \cite{zhang2018lpips}, face-fidelity metrics IDD and landmark distance (LMD), and non-reference metrics FID \cite{heusel2017fid} and NIQE \cite{mittal2012niqe}. Following \cite{wang2022restoreformer,wang2023restoreformer++}, IDD is the identity distance in ArcFace \cite{deng2019arcface} feature embedding. The smaller IDD denotes closer identity to the ground truth.

\textbf{Implementation Details}:
The whole training process consists of two stages. First, we jointly train the prior extractor and face restoration framework. Then, with fixed prior extractor as supervision, the prior generation diffusion model and face restoration framework is jointly optimized. During both training stages, we use Adam as the optimizer with learning rates of 1e-4 and 1e-5, respectively.

\textbf{Comparison with state-of-the-art methods:}
We compare with existing representative face restoration methods, including GAN-based methods HiFaceGAN \cite{yang2020hifacegan}, PSFRGAN \cite{chen2021psfrgan}, codebook-based methods CodeFormer \cite{zhou2022codeformer}, GeoMAR \cite{gan2026geomar}, diffusion-based methods PGDiff \cite{yang2023pgdiff}, DR2 \cite{wang2023dr2}, and InterLCM \cite{li2025interlcm}. The comparison results are presented in Table \ref{com_syn}, Table \ref{com_fsr}, Fig. \ref{fig_1} and Fig. \ref{fig_com_syn}. %

\textbf{Extreme face super-resolution.}
Table~\ref{com_fsr} reports the quantitative comparison at $\times32$ and $\times64$ upscaling. PriorNet ranks first on all seven metrics among the compared methods at both scales, with PSNR gains of 0.37dB and 0.56dB over the second-best methods, respectively. These consistent improvements demonstrate its effectiveness in preserving facial fidelity and perceptual quality, even at $\times64$ with only $8\times8$ input pixels. Figs.~\ref{fig_1} and \ref{fig_com_syn} show the visual comparisons for face super-resolution. Overall, PriorNet produces more natural and visually pleasing results, with facial structures and fine details that are closer to the HR references. As shown in Fig.~\ref{fig_1}, in the first example, DR2 produces softer eye contours, while GeoMAR generates a wider and rounder eye opening. In contrast, PriorNet better preserves the narrow eye opening and upper eyelid contour of the HR reference, resulting in a more faithful reconstruction. Similarly, in the first example of Fig.~\ref{fig_com_syn}, although PSFRGAN and CodeFormer recover recognizable facial structures, and GeoMAR produces relatively sharp details, their results still exhibit differences in facial appearance compared with the HR reference. PGDiff and DR2 tend to produce smoother facial details. PriorNet achieves a better balance between structural fidelity and visual naturalness, recovering more realistic facial details and an overall appearance closer to the HR reference.

\textbf{Blind face restoration.}
Table~\ref{com_syn} compares different methods on the CelebA-Test dataset under mixed degradations, including blur, downsampling, noise, and JPEG compression. PriorNet achieves the best PSNR (25.56\,dB), SSIM (0.6624), FID (39.27), NIQE (3.752), and IDD (0.3199), demonstrating its strong reconstruction quality and perceptual fidelity. It also achieves the second-best LPIPS (0.2462) and LMD (2.39), indicating competitive perceptual similarity and facial landmark accuracy. Overall, PriorNet achieves the best performance on most evaluation metrics, demonstrating its effectiveness. The bottom two rows of Fig.~\ref{fig_com_syn} present visual comparisons on blind face restoration under mixed degradations. In the first example, CodeFormer recovers relatively clear facial features, although some details appear less natural. DR2 produces overly smooth results, while GeoMAR restores sharper facial structures but introduces some unnatural local details. In contrast, PriorNet recovers clearer facial contours and finer details while maintaining a natural appearance. Similar improvements can be observed in the second example. Overall, PriorNet delivers more faithful and visually pleasing restoration results under complex degradations.

\begin{figure*}[t]
    \centering
    \includegraphics[width=0.96\linewidth]{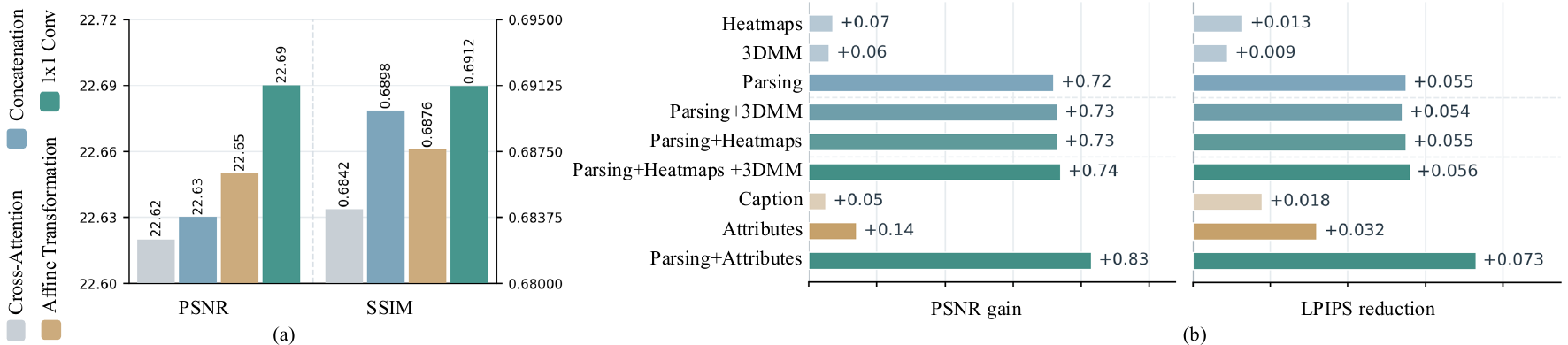}
    \caption{Ablation study of prior feature fusion (a) and different priors (b). Subfigure (b) shows the improvement over no prior.}%
    \label{fig_aba_prior}
\end{figure*}
\input{tab/table1}

\input{sec/ablation_study}

%% file: tab/table1.tex
\begin{table}[t]
\centering

\caption{Quantitative comparison on CelebA-Test dataset for blind face restoration. The \textbf{bolded} and \underline{underlined} values represent the first-best and the second-best performance.}
\resizebox{\linewidth}{!}{
\begin{tabular}{lcccccccc}
\hline
\textbf{Methods} & \textbf{PSNR$\uparrow$} & \textbf{SSIM$\uparrow$} & \textbf{LPIPS$\downarrow$} & \textbf{FID$\downarrow$} & \textbf{NIQE$\downarrow$} & \textbf{IDD$\downarrow$} & \textbf{LMD$\downarrow$} \\ %
\hline

HiFaceGAN \cite{yang2020hifacegan} & \underline{24.92} &0.6195&0.4770 &66.09& 4.916&  0.7310&3.16 \\ %
PSFRGAN \cite{chen2021psfrgan} & 24.71& \underline{0.6557}& 0.4240& 47.59& 5.123 &0.6664& 3.41\\

CodeFormer \cite{zhou2022codeformer}& 23.75 &0.6455&\textbf{0.2459}&54.15 &4.531&0.7497&2.99 \\

PGDiff \cite{yang2023pgdiff}& 22.48 &0.6137 & 0.3038& 43.83& 4.141& 0.4436& 4.08\\
DR2 \cite{wang2023dr2} &23.37 &0.6619 &  0.4139 & 57.77&  5.287& 0.5542&4.28\\
InterLCM \cite{li2025interlcm}&23.10 & 0.6423 &0.3664&55.56& 4.060&\underline{0.3210}&\textbf{2.14}\\

GeoMAR \cite{gan2026geomar} & 21.95 &0.6047&0.2719&\underline{40.66}&\underline{3.808}&0.8429&2.66\\
Ours &  \textbf{25.56} &\textbf{0.6624 }&\underline{0.2462} &\textbf{39.27}&\textbf{3.752}&\textbf{0.3199}& \underline{2.39} \\
\hline
\end{tabular}
}
\label{com_syn}
\end{table}

%% file: sec/ablation_study.tex
\subsection{Ablation Studies}

\noindent\textbf{Analysis of Different Prior}: We first examine the restoration utility of different facial priors before learning to generate their representations. For this analysis, all priors are obtained from the HR targets. We compare three structural priors (\textit{i.e.}, facial parsing maps, landmark heatmaps, and 3DMM coefficients) and two forms of textual guidance (\textit{i.e.}, caption and facial attribute). All variants are jointly trained under the same setting. As reported in Fig.~\ref{fig_aba_prior} (b),
parsing maps provide the largest improvement among
the evaluated structural priors while landmark heatmaps and 3DMM coefficients yield smaller gains. Unlike them, parsing maps explicitly describe the spatial extent and boundaries of facial regions and directly correspond with image locations, then facilitating alignment with the multi-scale restoration
features. We also pair parsing maps with landmark heatmaps and with 3DMM coefficients in separate experiments. Both combinations yield only marginal gains over parsing maps alone, so we retain parsing maps as structural prior in PriorNet. Towards textual semantic priors, attribute provide greater gains than captions. A possible explanation is that attributes concentrate the guidance on facial appearance, such as hairstyle, accessories, and expression, whereas captions include generic descriptions less relevant to FSR. More focused semantic content may help the model use textual information more effectively. We therefore adopt attribute descriptions as the textual prior. Combining parsing maps and attribute descriptions further improves performance over using either prior alone.

\noindent\textbf{Fusion of Prior and DiT Features.}
We compare four strategies for integrating multi-scale prior features into the DiT backbone: cross-attention, concatenation, affine modulation, and residual fusion with a $1\times1$ convolution. All variants use priors extracted from the HR targets
at evaluation to isolate the effect of feature fusion from errors in LR-conditioned prior generation. As shown in Fig.~\ref{fig_aba_prior} (a), cross-attention performs slightly worse than the other three strategies, with only small differences overall. Given the comparable performance of concatenation, affine modulation, and residual fusion, we adopt the $1\times1$ residual convolution as a simple fusion operator in the final model.

\input{tab/aba2}

\begin{figure}[t]
\centering
\includegraphics[width=\linewidth]{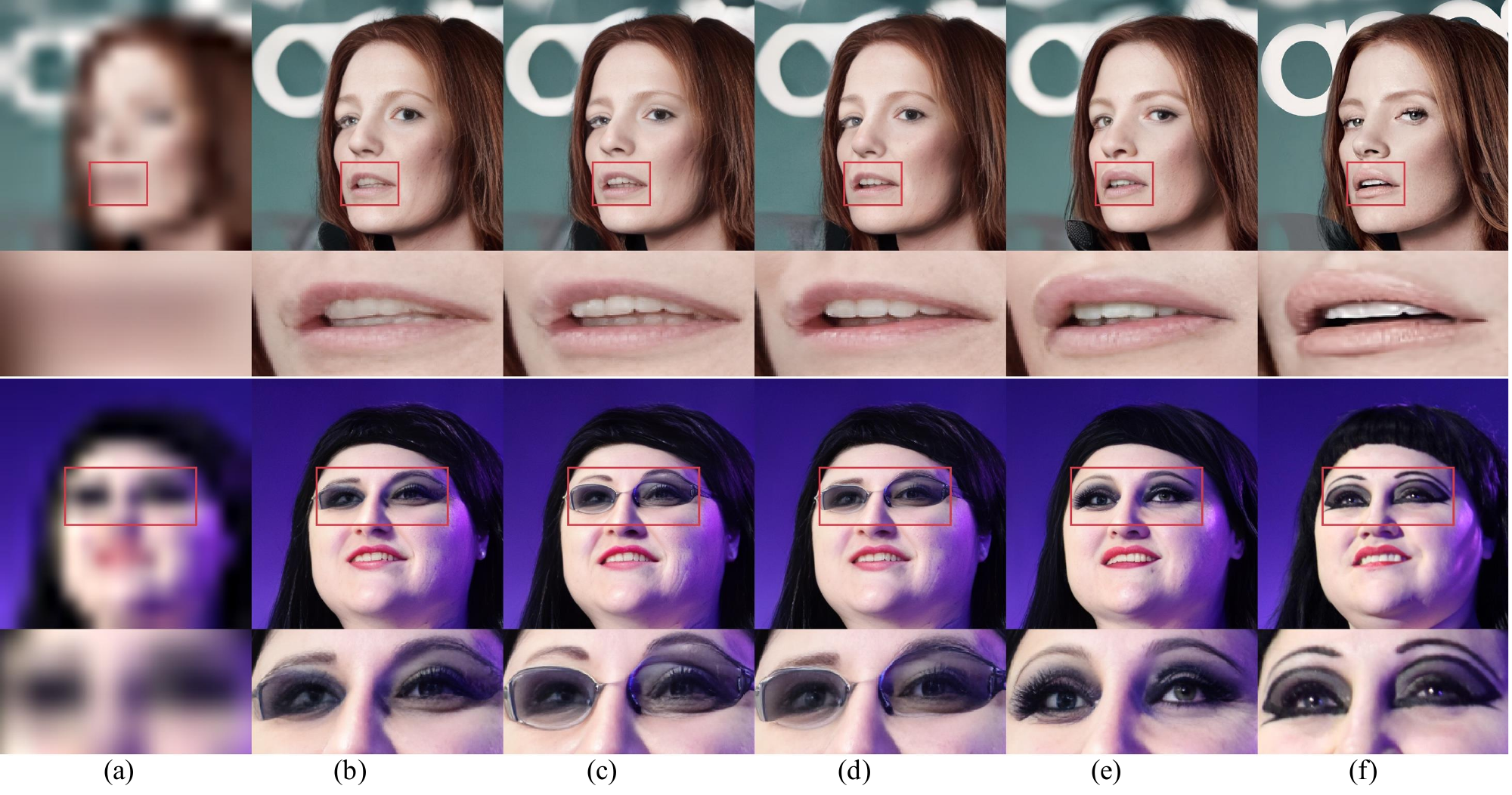}
\caption{Ablation study. (a): Input; (b): Model without prior; (c): Knowledge distillation; (d): Prior estimation; (e): Ours; (f): GT.}
\label{fig_com_aba}
\end{figure}

\noindent\textbf{Effect of Prior Representation Supervision.}
We investigate the role of prior representation supervision during the second training stage. Both variants are initialized from the same Stage~1 checkpoint and jointly optimize the prior generator and restoration network. The full model is trained with both the restoration loss $\mathcal{L}_{\mathrm{rest}}$ and the prior noise prediction loss $\mathcal{L}_{\mathrm{prior}}$, whereas the ablated variant uses only $\mathcal{L}_{\mathrm{rest}}$. Removing $\mathcal{L}_{\mathrm{prior}}$ leads to performance drops of 0.25 dB in PSNR and 0.0142 in SSIM. This indicates that supervision in the learned representation space is important for training the prior generator. Without this supervision, the generator is guided only by the final restoration objective, which does not explicitly constrain it to learn the unified prior representations established in Stage~1. Consequently, the generated representations may not provide effective prior guidance for face restoration. These results highlight the importance of explicitly supervising prior representation generation during joint training.

 \noindent\textbf{Effect of Prior Utilization Strategies.}
We compare four prior utilization strategies. The no-prior baseline directly reconstructs the HR face from the LR input. Knowledge distillation (KD) transfers guidance from an HR-prior-assisted teacher to a student during training, without requiring prior conditioning at inference. Prior estimation (PE) predicts individual facial priors from the LR input to guide restoration. In contrast, our approach learns a unified representation from HR-derived priors under the restoration objective and predicts this representation directly from the LR input during inference. As shown in Table~\ref{tab_kd}, our approach achieves the best results among the four settings. This suggests that explicitly predicting a unified representation tailored to the restoration task provides more effective guidance than transferring prior knowledge through distillation or directly estimating individual priors. The visual comparisons in Fig.~\ref{fig_com_aba} further support this observation. In the first example, our method reconstructs more distinct lip contours and tooth details, whereas the other strategies produce relatively less accurate mouth structures. In the second example, our method recovers clearer eye structures and finer details, demonstrating the benefit of the learned representation in preserving local facial features. Overall, these results demonstrate that learning a unified, restoration-oriented prior representation provides more effective guidance for recovering facial details.

%% file: tab/aba2.tex
\begin{table}[t]
\centering
\caption{Prior utilization strategy ablation.}%
\label{tab_kd}

\resizebox{0.7\linewidth}{!}{
\begin{tabular}{ccccc}
\toprule
 & PSNR & SSIM & LPIPS&IDD   \\
\midrule
No Prior & 21.86&0.6621&0.3524&0.8744 \\
KD & 21.90 &0.6603&0.3249&0.8621\\
PE &22.03&0.6692& 0.3233&0.7923\\
Ours& 22.16&0.6722&0.3114&0.7423 \\
\bottomrule
\end{tabular}
}
\end{table}